\documentclass[conference]{IEEEtran}

\usepackage{cite}
\usepackage{amsmath,amssymb,amsfonts}
\usepackage{graphicx}
\usepackage{textcomp}
\usepackage{xcolor}
\usepackage{booktabs}
\usepackage{multirow}
\usepackage{array}
\usepackage{tikz}
\usetikzlibrary{positioning,arrows.meta,fit,calc,decorations.pathreplacing}
\usepackage[hidelinks]{hyperref}
\usepackage[acronym]{glossaries}

\IEEEoverridecommandlockouts

\newcommand{\ms}{\,ms}

\graphicspath{{Figures/}}

\glsdisablehyper
\setacronymstyle{long-short}
\newacronym{semg}{sEMG}{surface electromyography}
\newacronym{emg}{EMG}{electromyography}
\newacronym{snn}{SNN}{spiking neural network}
\newacronym{ann}{ANN}{artificial neural network}
\newacronym{lif}{LIF}{leaky integrate-and-fire}
\newacronym{tcn}{TCN}{temporal convolutional network}
\newacronym{mac}{MAC}{multiply-accumulate}
\newacronym{svm}{SVM}{support vector machine}
\newacronym{lda}{LDA}{linear discriminant analysis}
\newacronym{mlp}{MLP}{multilayer perceptron}
\newacronym{maml}{MAML}{model-agnostic meta-learning}
\newacronym{ottt}{OTTT}{online training through time}
\newacronym{fpga}{FPGA}{field-programmable gate array}
\newacronym{lut}{LUT}{look-up table}

\begin{document}

\title{Tiny Spiking Network for Adaptive sEMG Gesture Recognition}

\author{\IEEEauthorblockN{Alessio Caviglia, Filippo Marostica, Alessandro Savino, and Stefano Di Carlo}
\IEEEauthorblockA{\textit{Control and Computer Engineering Department, Politecnico di Torino}\\
Turin, Italy\\
Email: \{alessio.caviglia, filippo.marostica, alessandro.savino, stefano.dicarlo\}@polito.it}
}

\maketitle

\begin{abstract}
Surface electromyography (sEMG) is a noise-like signal that drifts between donnings, so a wearable decoder must be small, extract what distinguishes gestures as the signal streams, and adapt to a new day cheaply. In this work, we present a spiking decoder in which neuron dynamics both encode and classify sEMG signals, without an input window, convolution, or vote. Resonators extract the amplitude of each electrode in three learned frequency bands; a fast and a slow leaky stage (10 and 400\,ms) hold the present and the recent past, and each stage sends an event only when it has moved by a fixed step. Lastly, a layer of leaky integrate-and-fire neurons and a leaky readout classify the events. With 6.6k parameters, recalibration included, the decoder matches published models on the Ninapro DB6 training days at a fraction of their size. On a new day, the encoder and the spiking layer stay frozen, and the readout is refitted in closed form, forward-only, from a single streamed read of 21 labeled movements, with 27\,KiB of running sums and no stored recording. To this refit we add an event skip path, fitted in the same read. Together, on later days, they close three quarters of the cross-session gap on DB6 and nearly all of it on GrabMyo.
\end{abstract}


\glsresetall

\section{Introduction}
\label{sec:intro}

The human body produces a wealth of signals, and technological advances have made it possible to record them with sensors smaller and more usable in daily life than ever before~\cite{frey2026biogapultra}. \Gls{semg}, the electrical activity of the muscles recorded from the skin, is one of the most widely used. \Gls{semg} has many real-world applications: it can drive gesture recognition, control prostheses, and, more broadly, enable interfaces between people and machines~\cite{scheme2011emg,kaifosh2025generic}. It is also a hard signal to decode, for two reasons. First, it is highly noisy, and its samples carry little information taken in isolation. What matters is how its power evolves over time~\cite{farina2014extraction}, so it cannot be handled like a structured input such as an image. Second, the signal a sensor produces drifts over time, increasing the complexity of a decoding task. In daily use, the electrodes may sit in slightly different positions; each person contracts their muscles in their own way; and fatigue changes the signal over the course of a session~\cite{kyranou2018causes}. 

\Glspl{snn} and neuromorphic hardware promise a low-power alternative to conventional decoders, but the promise is often hard to verify~\cite{yik2025neurobench}. Many works apply \glspl{snn} to static tasks such as image recognition, where the input has no time structure for neuron dynamics to exploit, so even on dedicated hardware they gain little over conventional networks~\cite{davies2021advancing}. Biosignals, on the other hand, with their complex, time-varying signals, seem a great fit. Below threshold, a spiking neuron integrates its input over time, so it smooths a noise-like signal by construction.
Spiking \gls{semg} decoders exist, but nearly all classify windows of the signal~\cite{donati2019discrimination,guo2024spgesture}, and few are tested across days~\cite{li2026stsnn,hou2026understanding}. To the best of our knowledge, none has been recalibrated across days on a public benchmark (Section~\ref{sec:background}). Whether neuron dynamics actually suit \gls{semg} gesture recognition remains an open question, raising two further questions. First, can a small decoder built from neuron dynamics alone, with no window, encode and classify \gls{semg} as accurately as conventional decoders, at a fraction of their size? Second, can such a decoder be cheaply updated to a new day, using only its output and without backpropagation?

In this work, we present a neuromorphic decoder for \gls{semg} gesture recognition, designed for resource-constrained devices, and test it on two cross-day datasets, Ninapro DB6~\cite{palermo2017repeatability} and GrabMyo~\cite{pradhan2022grabmyo}. We compare it with conventional decoders, from the classic myoelectric pipeline~\cite{hudgins1993myoelectric} to published deep networks~\cite{touko2026,burrello2022bioformer,zanghieri2020temponet}.

To answer the first question, we design the encoder around the signal, and we show how much it matters. Since a single instance of \gls{semg} taken in isolation is noise-like, conventional decoders look at the signal through windows to extract average quantities. Our network lets the neuron dynamics do the averaging, so it needs no window, convolution, or vote, and it computes as the signal streams from the sensor. We build on the idea of encoding signals with neuron dynamics~\cite{baracat2025population} and extend it with an encoder that extracts the quantities that tell gestures apart. Each electrode drives three resonators that extract the amplitude of the signal within learned frequency bands. Then, each amplitude flows through a chain of two leaky stages, with time constants of 10\ms{} and 400\ms{}, and each stage emits a signed event only when it has moved by a fixed step. The events drive a layer of \gls{lif} neurons and a leaky readout that gives the classification decision. The whole decoder, recalibration included, has 6.6k parameters, a fraction of the size of the closest competitors~\cite{touko2026,burrello2022bioformer,zanghieri2020temponet}.

The second question is about the drift. On a new day, because of the signal's drift,  the accuracy of the decoder falls from 79.6 to 52.6\% on DB6. To recover it without storing the recording and without fine-tuning via backpropagation through time, we leave the encoder and the spiking layer unchanged and adapt only the output. The readout is refitted in closed form on the hidden spikes, which needs no gradient through the network. To strengthen the adaptation, we propose an \emph{event skip path}, included in the readout refit and fitted from the same calibration in the same single read. It is a skip connection, absent from the trained network, that allows the readout to also hear the encoder's slow-stage band amplitudes. The amplitudes are sent as events, one for each fixed-factor change, as in event cameras~\cite{lichtsteiner2008dvs}. Everything runs forward only, with a single read of the calibration recordings as they stream, and no recording is stored. From three labeled repetitions per grasp, 21 movements, the decoder reaches 72.8\% on DB6 and 86.9\% on GrabMyo.
Besides the popular benchmark DB6, we test on GrabMyo, which records with a different type of sensor. Since \gls{semg} sensors vary widely, we want to see which of our choices carry over to new ones and which do not.

To summarise, our contributions are (i) a window-free spiking decoder for \gls{semg} with 6.6k parameters, in which resonator neurons extract band amplitudes and two leaky stages hold the present and the recent past, sending events only when they change; (ii) the event skip path, a small addition to the standard closed-form refit of the readout that adds 344 weights on DB6 and is fitted in the same single read, without backpropagation, keeping the network frozen; and (iii) an evaluation on two cross-day datasets with differential and monopolar sensors, with ablations of the encoder and the skip path. The code is available at \url{https://github.com/smilies-polito/tiny-semg-snn}.

Section~\ref{sec:background} covers the background and prior work, Section~\ref{sec:method} the decoder and its recalibration, Section~\ref{sec:results} the protocol and results, and Section~\ref{sec:conclusion} concludes the paper.

\section{Background and Related Work}
\label{sec:background}

\subsection{sEMG: information in averages, drift across days}
\begin{figure}[t]
\centering
\includegraphics[width=\linewidth]{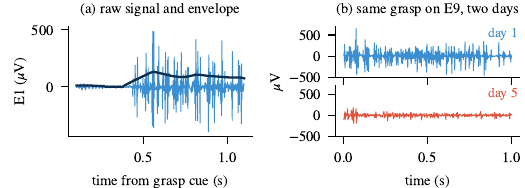}
\caption{(a)~One DB6 grasp on one electrode, from rest to contraction. (b)~One grasp on one electrode, recorded on day~1 and on day~5 and drawn on the same scale.}
\label{fig:semg}
\end{figure}

The \gls{semg} signal is the sum of the motor-unit action potentials under the electrode, a noise-like signal whose useful content lies between about 20 and 450\,Hz~\cite{deluca2010filtering}. As shown in Fig.~\ref{fig:semg}a, a single sample carries little information, forcing decoders to work on averaged quantities (e.g.,  the amplitude and other time-domain features of a window of samples~\cite{hudgins1993myoelectric}, or descriptors of the power spectrum~\cite{khushaba2014towards}).

An additional challenge for \gls{semg} signals is that the input distribution shifts considerably between donnings (Fig.~\ref{fig:semg}b). This is due to the fact that electrodes can shift by up to a centimetre~\cite{kyranou2018causes}, skin contact varies over time, and arm posture and contraction strength differ. Each of these sources of drift significantly lowers decoding accuracy~\cite{kyranou2018causes, campbell2020confounding}. Palermo et al.\ showed that, on DB6, a classifier may lose 27 points between the morning and afternoon recordings of the same day~\cite{palermo2017repeatability}, while Kaifosh et al.\ reported that, across people, the shift is even larger~\cite{kaifosh2025generic}. Therefore, in real applications, the decoder must be recalibrated at every donning using a few labeled repetitions of each gesture~\cite{le2024covariate}, and on a wearable this recalibration must run on the device.

\begin{figure*}[!t]
\centering
\includegraphics[width=\textwidth]{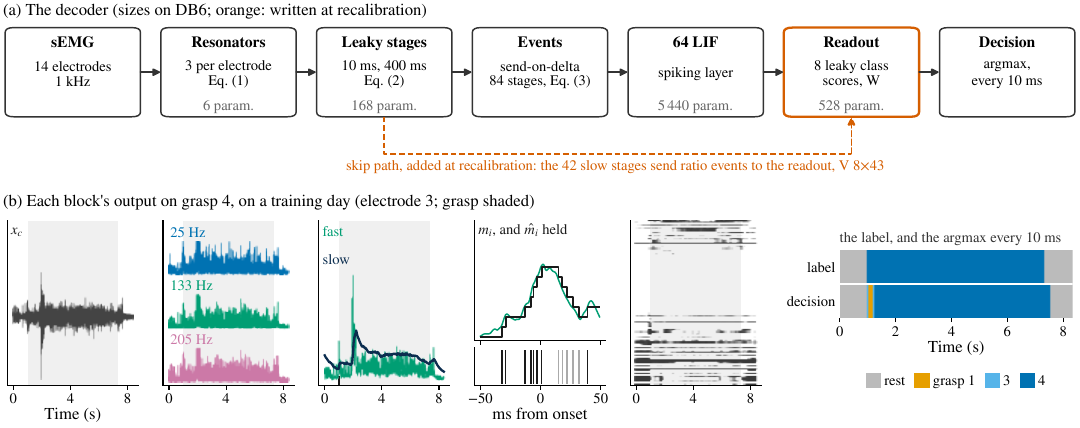}
\caption{The decoder. (a)~Its blocks, with their sizes and trained parameters on DB6; in orange, what recalibration writes: the readout weights $\mathbf W$ and the event skip path. (b)~The output of each block of (a) for one grasp on a training day, from the raw signal to the decision every 10\ms{}.}
\label{fig:net}
\end{figure*}

\subsection{Spiking sEMG decoders}
Spiking \gls{semg} decoders have shown that the signal can be classified on neuromorphic hardware, from mixed-signal chips~\cite{donati2019discrimination} to an asynchronous processor that learns on chip~\cite{zhang2024anpi}. The first decoders delta-modulated the raw signal and, since it is noise-like, still classified the events over fixed segments~\cite{donati2019discrimination,ma2020emg}.
In the context of finger-angle regression, Baracat et al.~\cite{baracat2025population} showed that the averaging can be left to populations of \gls{lif} neurons with heterogeneous time constants with no window. Resonate-and-fire neurons have been used for \gls{semg}, but as a front end tuned to reconstruct the signal, followed by a spiking classifier on 260\ms{} chunks~\cite{manna2026rf}. As a benchmark for its on-device learning, the processor in~\cite{zhang2024anpi} retrains its full network to adapt to a rotated armband and to a new person on SeNic~\cite{zhu2022senic}. Finally, SpGesture~\cite{guo2024spgesture} adapts to new forearm postures without labels, but it requires surrogate-gradient training over several epochs of the new data. Few spiking decoders are tested across days, but none of those adapt~\mbox{\cite{li2026stsnn,hou2026understanding}}. To our knowledge, no spiking \gls{semg} decoder has yet been recalibrated across days on a public benchmark.

\subsection{Decoders on DB6 and GrabMyo}
Ninapro DB6~\cite{palermo2017repeatability} is a \gls{semg} dataset recorded to measure how grasp recognition holds across days. Deep decoders trained on it use both temporal convolutions~\cite{zanghieri2020temponet} and embedded transformers~\cite{burrello2022bioformer}. These approaches improve recognition accuracy on subsequent recording sessions, but their model parameters remain unchanged after training. Consequently, they cannot actively adapt to new signal distributions encountered during deployment. They classify windows, and their accuracy depends on whether rest and transitions are scored. There are examples of efficient recalibration. Le et al.\ demonstrated that a \gls{lda} retrained on one repetition of each gesture of the new session is a strong baseline, close to domain adaptation~\cite{le2024covariate}, and the baseline any cheap recalibration must beat.
Li et al.~\cite{li2026hlcdem} designed an on-chip decoder for drift within a session, which works by learning online from unlabelled data. They test it across DB6 sessions as a secondary experiment, on the seven grasps alone and after a majority vote over consecutive windows. The work most closely related to ours, Touko et al.~\cite{touko2026}, investigates several strategies for adapting a causal \gls{tcn} with 47k parameters to each new session. The best-performing strategies, fine-tuning and meta-learned adapters, require backpropagation through the entire network, whereas adaptive batch normalization achieves 67.9\% accuracy without backpropagation. 

GrabMyo~\cite{pradhan2022grabmyo}, comprising recordings from 43 participants on days 1, 8, and 29, has been used by LibEMG~\cite{eddy2025libemg} to benchmark the cross-day performance of feature-based classifiers without adaptation. To the best of our knowledge, no previous study has evaluated cross-day recognition performance with adaptation on this dataset.

\section{Methodology}
\label{sec:method}

\begin{figure*}[t]
\centering
\input{Figures/method_numbers}
\begin{tikzpicture}[font=\scriptsize, >={Stealth[length=3pt]}, x=1cm, y=1cm,
  frz/.style={draw=black!45, fill=black!6, rounded corners=2pt, align=center, inner sep=2pt, minimum width=1.3cm, minimum height=0.6cm},
  cal/.style={draw=#1, dashed, rounded corners=2pt, inner sep=1.5pt},
  keep/.style={draw=#1, rounded corners=2pt, inner sep=1.5pt},
  hd/.style={font=\scriptsize\bfseries, anchor=base west, inner sep=0pt},
  lab/.style={font=\scriptsize, inner sep=1pt},
  note/.style={font=\scriptsize, inner sep=1pt, text=black!70, align=left},
  arr/.style={->, semithick, #1}, arr/.default=black!70]
  \colorlet{cW}{blue!60!black}\colorlet{cV}{orange!85!black}
  \foreach \x/\t in {0/{frozen}, 2.0/{state per connection, calibration only}, 7.0/{running sums, one read},
                     10.55/{two solves, once}, 14.3/{recalibrated readout}}
    \node[hd] at (\x, 0.05) {\t};
  \node[frz, anchor=west] (enc) at (0,-0.75) {encoder};
  \node[frz, anchor=west] (lif) at (0,-1.85) {64 LIF};
  \draw[arr] (enc) -- (lif);
  \node[frz, fill=white, draw=black!30, minimum height=0.4cm, anchor=west] (cue) at (0,-2.85) {guided cue};
  \node[keep=cV, align=center, anchor=west] (sod) at (2.15,-0.75) {events of $\log s_{c,b,2}$\\[-1pt]step $\Delta=0.1$};
  \draw[arr=cV] (enc) -- (sod);
  \node[lab, cV, anchor=south] at ($(enc.east)!0.5!(sod.west)$) {\MSkipIn};
  \node[cal=cV, anchor=west] (lsum) at (4.6,-0.75) {\includegraphics[width=1.85cm,height=0.6cm]{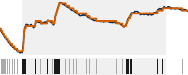}};
  \node[lab, cV, anchor=south] at (lsum.north) {$\ell_i$: sum of its events};
  \draw[arr=cV] (sod) -- (lsum);
  \node[cal=cW, anchor=west] (tr) at (4.6,-1.85) {\includegraphics[width=1.85cm,height=0.6cm]{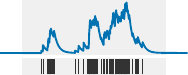}};
  \node[lab, cW, anchor=south] at (tr.north) {$x_j$: trace, $\tau=\MSharedTau$\ms};
  \draw[arr=cW] (lif) -- node[above, lab]{64 spike trains} (tr);
  \node[cal=black!50, anchor=west] (lb) at (4.6,-2.85) {\includegraphics[width=1.85cm,height=0.14cm]{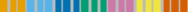}};
  \node[lab, anchor=south, text=black!70] at (lb.north) {$\mathbf y$, weighed $1/$class size};
  \draw[arr] (cue) -- (lb);
  \node[cal=black!60, anchor=north west, inner sep=2pt] (sums) at (7.05,-0.3) {\includegraphics[width=2.45cm,height=2.25cm]{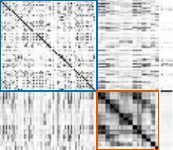}};
  \node[lab, cW, anchor=north east] at (sums.north west) {$\mathbf G$};
  \node[lab, anchor=north west] at (sums.north east) {$\mathbf B$};
  \foreach \s/\c in {lsum/cV, tr/cW, lb/black!70}
    \draw[arr=\c] (\s.east) -- (sums.west |- \s.east);
  \node[lab, anchor=south, align=center] at ($(tr.east)!0.5!(sums.west |- tr.east)$) {$\mathbf a$};
  \node[note, anchor=north west, text width=3.3cm] at ([yshift=-1pt]sums.south west)
    {every 10\ms: $\mathbf G\mathrel{+}=\omega\mathbf a\mathbf a^{\!\top}\!$, $\mathbf B\mathrel{+}=\omega\mathbf a\mathbf y^{\!\top}$\\[-1pt]
     fixed size: \MState{} values, \MKiB\,KiB};
  \node[keep=cW, anchor=west] (W) at (10.6,-0.75) {\includegraphics[width=2.4cm,height=0.42cm]{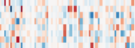}};
  \node[lab, cW, anchor=south west] at (W.north west) {$\mathbf W=\mathbf B_x^{\!\top}(\mathbf G_{xx}{+}\rho\mathbf I)^{-1}$};
  \node[keep=cV, anchor=west] (V) at (10.6,-1.85) {\includegraphics[width=1.6cm,height=0.42cm]{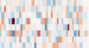}};
  \node[lab, cV, anchor=north west, align=left] at (V.south west) {$\mathbf V$ fits what $\mathbf W$ leaves,\\[-1pt]$\mathbf y-\mathbf W\mathbf x$, from the\\[-1pt]cross sums $\mathbf G_{\ell x}$};
  \draw[arr] (sums.east |- W) -- node[above, lab]{65} (W.west);
  \draw[arr] (sums.east |- V) -- node[above, lab]{43} (V.west);
  \draw[arr=cW] ([xshift=0.35cm]W.south west) -- ([xshift=0.35cm]V.north west);
  \node[lab, anchor=west] (sp) at (14.3,-0.75) {spikes};
  \node[lab, anchor=west] (ev) at (14.3,-1.85) {events};
  \node[keep=cW, minimum size=0.42cm] (mW) at (15.6,-0.75) {$\mathbf W$};
  \node[keep=cV, minimum size=0.42cm] (mV) at (15.6,-1.85) {$\mathbf V$};
  \draw[arr=cW] (sp) -- (mW);
  \draw[arr=cV] (ev) -- (mV);
  \node[draw=black!60, circle, inner sep=0.3pt] (plus) at (16.75,-1.3) {$+$};
  \draw[arr=cW] (mW) -| node[pos=0.25, above, lab]{leaky} (plus);
  \draw[arr=cV] (mV) -| node[pos=0.25, below, lab]{held} (plus);
  \node[lab, anchor=west] at (plus.east) {argmax};
  \node[note, anchor=west] at (14.3,-2.42) {session 10, accuracy};
  \foreach \r/\n/\a/\c in {0/frozen/\MAccNone/black!35, 1/{refit $\mathbf W$}/\MAccRefit/cW, 2/{$+\,\mathbf V$}/\MAccBoth/cV} {
    \node[note, anchor=east] at (15.5,-2.72-0.25*\r) {\n};
    \fill[\c] (15.55,-2.63-0.25*\r) rectangle ++(0.025*\a,-0.18);
    \node[lab, anchor=west] at (15.55+0.025*\a,-2.72-0.25*\r) {\a\%};
  }
\end{tikzpicture}
\caption{Recalibration on a new day. The network stays frozen (grey blocks); dashed blocks exist only during calibration. $\ell_i$ is the running sum of the skip-path events of slow stage $i$, and $x_j$ the trace of hidden neuron $j$; together they fill $\mathbf G$ and $\mathbf B$ (Eq.~\eqref{eq:sums}). Once calibration ends, two linear solves give $\mathbf W$ and $\mathbf V$. Right: the recalibrated readout at inference, where both the hidden spikes and the skip-path events drive the classification.}
\label{fig:adapt}
\end{figure*}

The proposed \gls{semg} decoding pipeline has three stages that work together (Fig.~\ref{fig:net}). The encoder is the interface between the sensors and the network: it extracts from the raw signal the quantities that tell gestures apart, and turns them into events. The spiking network classifies the events. The adaptation stage recalibrates on every new session. The rest of this section describes each part in turn.

\subsection{Encoder}
\label{sec:network}
The encoder's task is to extract the information needed to distinguish gestures from the raw \gls{semg} signal. We designed it by linking our choices to observations or properties of the input signal. The result shows how neuron dynamics integrate with this type of data.

\paragraph{Resonator bands}

An important feature for gesture recognition is the distribution of signal power across frequencies~\cite{khushaba2014towards}. To extract this information in a streaming manner without explicit windowing, we exploit the subthreshold dynamics of a resonate-and-fire neuron~\cite{izhikevich2001resonate}, which are also supported by neuromorphic hardware such as Loihi~2~\cite{orchard2021loihi2}. We refer to this component as a resonator. Its state is represented by a complex variable that undergoes damped oscillations at a characteristic frequency. Inputs arriving in phase with the oscillation reinforce the response, whereas inputs arriving in opposite phase cancel each other~\cite{izhikevich2001resonate}. As a result, frequency components close to the resonator’s characteristic frequency produce a stronger response than those further away. The magnitude of the resonator's state therefore gives a continuous measure of the signal power around that frequency.
Each channel $x_c[t]$ drives $B=3$ resonators:
\begin{equation}
z_{c,b}[t]=r_b\,e^{\,i\omega_b}\,z_{c,b}[t-1]+x_c[t],\quad e_{c,b}[t]=(1-r_b)\,|z_{c,b}[t]|.
\label{eq:res}
\end{equation}
Here $f_b$ is the frequency of band $b$, with $\omega_b=2\pi f_b\,\Delta t$ and $\Delta t=1$\ms{}, and the damping time $\gamma_b$, with $r_b=e^{-\Delta t/\gamma_b}$, sets how long inputs keep adding up and hence the width of the band. The envelope $e_{c,b}$ is the amplitude of channel $c$ in band $b$, scaled by $1-r_b$ so that all bands have the same gain.
The center frequencies $f_b$ and the damping times $\gamma_b$ are trained with the rest of the network. They are shared by all channels, so the three bands add only 6 parameters.

\paragraph{Temporal cascade}    
While band energies from the resonators are already smoothed, they are insufficient, since the \gls{semg} signal is noise-like and the information lies in averaged quantities over hundreds of milliseconds.
Therefore, each envelope $e_{c,b}$ drives a chain of two leaky stages ($M$ stages in total), the second reading the first with a one-step delay:
\begin{equation}
\begin{aligned}
s_{c,b,1}[t]&=\alpha_{1}s_{c,b,1}[t-1]+(1-\alpha_{1})\,e_{c,b}[t],\\
s_{c,b,2}[t]&=\alpha_{2}s_{c,b,2}[t-1]+(1-\alpha_{2})\,s_{c,b,1}[t-1],
\end{aligned}
\label{eq:cascade}
\end{equation}
with $\alpha_j=e^{-1/\tau_j}$ per millisecond, $\tau_1=10$\ms{} and $\tau_2=400$\ms{}, both fixed. The fast stage provides the present information. The slow stage applies a kernel that rises within about 10\ms{} and decays over about 400\ms{}, giving every hidden neuron access to the recent past without a delay line or buffer.

\paragraph{Send-on-delta events}
To exploit the low-power operation of \glspl{snn}, we turn the stage outputs of~\eqref{eq:cascade} into events with a send-on-delta scheme. Each stage $s_{c,b,j}$ sends a signed event each time it has moved by a step $\delta_{c,b,j}$ from the last value it sent~\cite{miskowicz2006sod}, and the receiver accumulates the events:
\begin{equation}
\begin{aligned}
\hat s_{c,b,j}[t]&=\hat s_{c,b,j}[t-1]+\delta_{c,b,j}\,n_{c,b,j}[t],\\
n_{c,b,j}[t]&=\Big\lfloor \tfrac{s_{c,b,j}[t]-\hat s_{c,b,j}[t-1]}{\delta_{c,b,j}}\Big\rceil_0 .
\end{aligned}
\label{eq:delta}
\end{equation}
Here $\lfloor\cdot\rceil_0$ rounds towards zero. We send events after the filtering, not from the raw signal, as an event-camera pixel does~\cite{lichtsteiner2008dvs}: a stage moves and sends events only when muscle activity changes.
The step $\delta_{c,b,j}$ is 0.2 of each stage's spread.

\begin{figure*}[t]
\centering
\includegraphics[width=\textwidth]{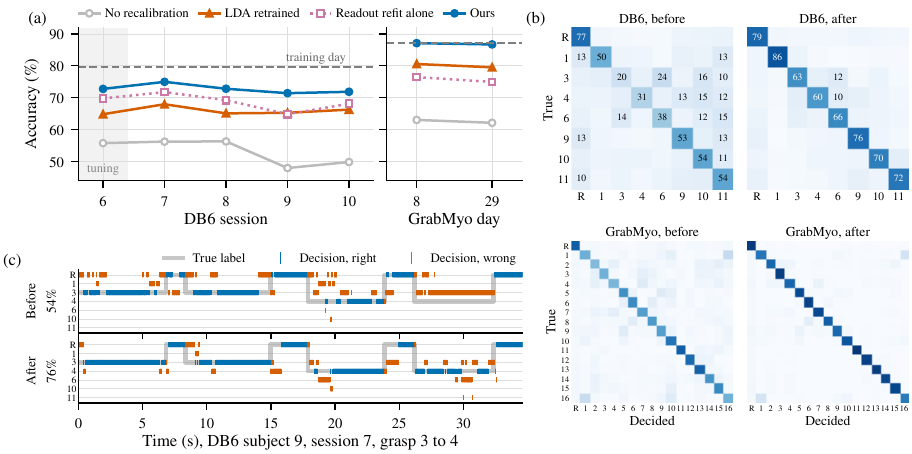}
\caption{Recalibrated accuracy, $k=3$, network frozen. (a)~Accuracy on every test session (DB6) and day (GrabMyo): no recalibration, \gls{lda} retrained on the same repetitions, the readout refit alone and ours; dashed: the training day's held-out accuracy. (b)~Confusion matrices before and after recalibration; R: rest. (c)~About 35\,s of the continuous stream around a change of grasp, with the true label and every 10\ms{} decision.}
\label{fig:main}
\end{figure*}

\paragraph{Bipolar dendrite (GrabMyo only)}
The two considered datasets differ in one respect that the encoder has to handle. GrabMyo records each electrode relative to a common reference, so every channel carries a large component shared by the whole ring.
We remove it with a dendrite, an input branch that combines inputs before they reach the neuron. Here it receives one electrode as excitatory and its neighbor around the ring as inhibitory input, so it passes on the difference $d_c[t]=x_c[t]-x_{c+1}[t]$. Each $d_c$ enters the resonators as an extra channel. The dendrite learns nothing and holds no state. DB6 already records with differential sensors and does not use it. The dendrite is therefore an option that lets the same encoder serve both monopolar and bipolar recordings.

\subsection{Spiking layer and readout}
A final classification stage uses the events from~\eqref{eq:delta} to drive a population of $N=64$ feed-forward \gls{lif} neurons, and a leaky readout with one trained time constant per class integrates their spikes into one score per class. Every 10\ms{} the readout produces a decision using an argmax. This block classifies the events as they arrive, and its connections hold most of the network's parameters.

\subsection{Adaptation to new sessions}
\label{sec:readout}

A new session starts with a short calibration of $k$ labeled repetitions of every gesture. The encoder and the spiking layer stay frozen and only the readout changes. The weights $\mathbf W$ of its connection from the hidden layer are refitted, and a smaller new connection, the \emph{event skip path}, is added directly from the encoder, with weights $\mathbf V$ fitted on the same calibration. Refitting only the output stage on fixed features is the classic myoelectric recalibration~\cite{le2024covariate}, but here it is not enough (Section~\ref{sec:main}). Many of the errors it leaves are swaps between steadily held grasps that differ in the relative levels of their bands. The skip path gives the readout these levels directly, on a log scale, which makes them robust to a new donning. It is added to a frozen model only during adaptation, fitted in closed form, and carried by events. After recalibration, the readout computes
\begin{equation}
\begin{aligned}
\mathbf o_W[t]&=\beta\,\mathbf o_W[t-1]+\mathbf W\,[\mathbf h[t];1], \\
\mathbf o_V[t]&=\mathbf o_V[t-1]+\mathbf V\,\mathbf n[t], \\
\mathbf o[t]&=\mathbf o_W[t]+\mathbf o_V[t],
\end{aligned}
\label{eq:inference}
\end{equation}
where $\mathbf h[t]$ are the hidden spikes, the appended 1 gives a bias, and $\mathbf n[t]$ are the signed events of the skip path. $\mathbf o_W$ is the usual leaky membrane of the $C$ readout neurons, with decay $\beta$. $\mathbf o_V$ is an offset driven by changes: each event moves it with $C$ additions, and since the events are signed, it stays bounded and needs no leak. Every 10\ms{}, $\mathbf o_V$ is added to the $C$ membranes $\mathbf o_W$ and the argmax of the sum $\mathbf o$ is the decision (Fig.~\ref{fig:adapt}, right). Sending the levels as events rather than as analog values keeps the path cheap because it works only when a level changes and only with additions. 

\paragraph{Event skip path}
The skip path reads only the slow 400\ms{} stage of each channel--band pair, half of the $M$ stages that feed the hidden layer. The fast stage is omitted to reduce the cost of the skip connection, with only a limited loss in accuracy (Section~\ref{sec:where}). The network relies more on the longer memory than on fast transitions.
Each stage sends events with send-on-delta~\eqref{eq:delta} of its log level $\log s_{c,b,2}$, floored at its event step $\delta_{c,b,2}$, with one step $\Delta=0.1$ for all stages. An event thus marks a change in the level by a factor $e^{\pm\Delta}$, about 10\%, as an event-camera pixel does for brightness~\cite{lichtsteiner2008dvs}. The logarithm makes the path less sensitive to a new donning. A fixed step $\delta_{c,b,2}$, set on the training sessions, would be too coarse for an electrode that reads weaker after a new donning and too fine for one that reads stronger. Without the logarithm, the same path loses 0.9 to 1.2 points (Section~\ref{sec:where}). 
Slow stages also seldom change by 10\%, so the path sends 23 to 45 times fewer events than a path that reads both stages and needs about half the calibration state.

\paragraph{Recalibration}

Refitting only the output stage on fixed features is the classic myoelectric recalibration~\cite{le2024covariate}; we do it by least squares. During calibration, we look for the readout weights whose outputs best match the label of the gesture being performed, with a small penalty for large weights. The solution depends only on two running sums, computed as the calibration streams through the frozen network, and a single linear solve at the end yields the weights~\cite{haykin2014adaptive}. We add the skip path to this fit as a second set of inputs, fitted on what the refitted readout still gets wrong.

The inputs of the recalibration are states that exist only during this phase: a leaky trace $\mathbf x$ of each hidden neuron's spikes with a decay that is the median of the trained readout decays, and the running sum $\boldsymbol\ell$ of the events of each skip-path stage. At every decision point $p$ they are stacked as $\mathbf a=[\mathbf x;\boldsymbol\ell;1]$ and added to
\begin{equation}
\mathbf G=\textstyle\sum_p \omega_p\,\mathbf a[p]\,\mathbf a[p]^{\top},\qquad \mathbf B=\textstyle\sum_p \omega_p\,\mathbf a[p]\,\mathbf y[p]^{\top},
\label{eq:sums}
\end{equation}
where $\mathbf y[p]$ is the one-hot label, so $\mathbf B$ only grows in the column of the current gesture. $\omega_p$ weighs each point by one over the size of its class, so that rest, which fills most of the calibration, does not dominate. Since the calibration is guided, the class sizes are known in advance, and the weights can be applied while the sums are built.

We fit $\mathbf W$ to the hidden traces alone, exactly as in classic recalibration, and then fit $\mathbf V$ to the levels, using the error $\mathbf y-\mathbf W\mathbf x$ as the target. $\mathbf W$ is thus the same as without the skip path, and $\mathbf V$ only adds a correction on top. The cross terms of $\mathbf G$ give this error, so the skip path needs no second pass:
\begin{equation}
\begin{aligned}
\mathbf W&=\mathbf B_x^{\top}(\mathbf G_{xx}+\rho_W\mathbf I)^{-1},\\
\mathbf V&=(\mathbf B_\ell-\mathbf G_{\ell x}\mathbf W^{\top})^{\top}(\mathbf G_{\ell\ell}+\rho_V\mathbf I)^{-1},
\end{aligned}
\label{eq:solve}
\end{equation}
where $\rho_W$ and $\rho_V$ are the ridge strengths (Section~\ref{sec:experiments}).

\paragraph{Cost of calibration}
Recalibration changes nothing inside the network: it writes only the readout weights, $C(N+1)$ in $\mathbf W$ and at most $C(M/2+1)$ in $\mathbf V$, which the parameter counts we report include. While the calibration runs, the only state it keeps is the traces that follow the hidden spikes and the skip-path events, and the running sums~\eqref{eq:sums}, to which every decision adds one outer product and one column. This state has a fixed size, set by $N+M/2$ rather than the calibration length, and is discarded once the weights are solved. The solve, two small linear systems of order $N+1$ and $M/2+1$, runs once per session after the calibration and outside the real-time loop. Fine-tuning by backpropagation through time, by contrast, must store the network's states over the whole recording and iterate over them.

\section{Results}
\label{sec:results}
\label{sec:experiments}

\begin{figure}[t]
\centering
\includegraphics[width=\linewidth]{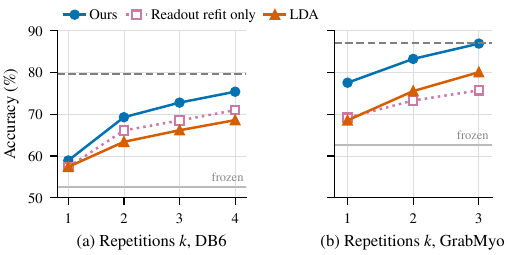}
\caption{Accuracy against labeled repetitions per gesture: ours, the readout refit without the skip path, and the \gls{lda} retrained on the same repetitions; grey: no recalibration; dashed: the training day's held-out accuracy.}
\label{fig:budget}
\end{figure}

We tested our architecture on Ninapro DB6~\cite{palermo2017repeatability} (10 subjects, 14 channels, seven grasps and rest) and GrabMyo~\cite{pradhan2022grabmyo} (43 subjects, 16 channels, 17 classes). Both are resampled to 1\,kHz with a polyphase anti-aliasing filter, from 2\,kHz and 2048\,Hz, and no other filter is applied. DB6 has differential electrodes, and from GrabMyo we use the 16 forearm electrodes, two rings of eight. Each channel is z-scored using the mean and standard deviation of the training repetitions, which are kept fixed in every subsequent session. On DB6, each network trains on sessions 1--5 (repetitions 1--10, with 11--12 for validation); in each later session, the first $k$ repetitions of every grasp calibrate, and repetitions 5--12 are scored. On GrabMyo, it trains on day 1 (trials 1--6, trial 7 for validation); on days 8 and 29, trials 1--$k$ calibrate and trials 4--7 are scored. Networks are trained by backpropagation through time with a surrogate gradient~\cite{neftci2019surrogate}. Recalibration's hyperparameters are tuned on DB6 session~6 and on five GrabMyo subjects, so we report sessions 7--10 and the other 38 subjects. A decision is produced every 10\ms{} and the whole stream is scored, rest and transitions included, with no voting or smoothing. Unless stated otherwise, accuracy is averaged over three seeds, then over subjects. When we compare two methods, the difference in accuracy is the mean $\pm$ standard error over subjects, with the number of subjects on which it is positive and $p$, the two-sided Wilcoxon signed-rank test on the paired per-subject accuracies.

\subsection{Cross-session accuracy}
\label{sec:main}

Recalibrated on $k=3$ repetitions per gesture (21 movements on DB6) in one read, with the network frozen, the decoder rises from 52.6 to 72.8\% on DB6 and from 62.6 to 86.9\% on GrabMyo (Fig.~\ref{fig:main}a). This closes three quarters of the gap to the training days on DB6 (79.6\%) and all but 0.2 points of it on GrabMyo (87.1\%). An \gls{lda} retrained on the same repetitions stays $6.6\pm0.7$ points lower on DB6 (10/10, $p=0.002$) and $6.9\pm0.8$ lower on GrabMyo (37/38, $p<10^{-10}$). The event skip path adds $4.3\pm0.8$ points on DB6 (10/10, $p=0.002$) and $11.2\pm0.6$ on GrabMyo (38/38, $p<10^{-11}$), on every session. Each session is recovered from its own calibration.

Without recalibration, rest is still recognized (77\% on DB6, 82\% on GrabMyo), but the gestures are not: 20 to 54\% of each DB6 grasp's decisions are right (Fig.~\ref{fig:main}b). After it, every DB6 grasp reaches 60 to 86\%, and every GrabMyo gesture 71 to 97\%; on DB6, the remaining errors are swaps among a few similar grasps. Fig.~\ref{fig:main}c shows how they fall in time around a typical change of grasp.

\subsection{Ablations}
\label{sec:where}
\label{sec:pipe-results}
\label{sec:datasets}
\label{sec:budget-results}
\label{sec:net-results}

\begin{figure}[!t]
\centering
\includegraphics[width=\linewidth]{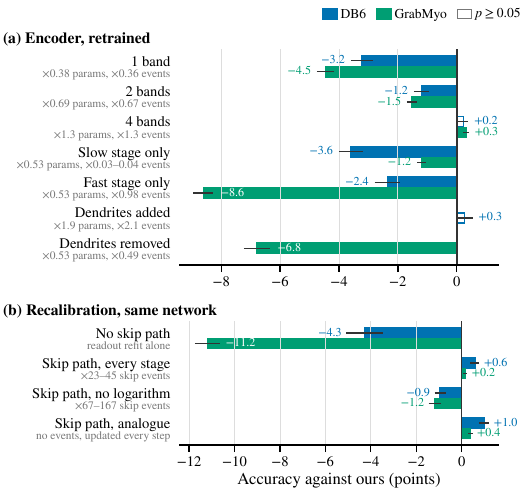}
\caption{Bars give the accuracy against ours. (a)~Encoder ablation; in grey, its parameters and events against ours. (b)~Recalibration ablation; in grey, the skip path's events against ours.}
\label{fig:ablation}
\label{fig:nets}
\end{figure}

\begin{table}[t]
\centering
\caption{Comparison with published results, accuracy (\%). Val.: training days, held out. None, Adapted: later days without and with recalibration.}
\label{tab:sota}
\footnotesize
\setlength{\tabcolsep}{4pt}
\begin{tabular}{@{}lrrrr@{}}
\toprule
 & Params & Val. & None & Adapted \\
\midrule
\multicolumn{5}{@{}l}{\textit{Ninapro DB6, sessions 1--5 $\to$ 6--10}} \\
TEMPONet~\cite{zanghieri2020temponet}$^a$ & 460k & 54.5 & 49.6 & -- \\
\gls{tcn}~\cite{touko2026}$^b$ & 47k & 78.6 & 59.4 & 67.9 / 70.0 / 74.1 \\
\textbf{Ours} & 6.6k & 79.6 & 53.3 & \textbf{72.8} \\
\gls{lda}, retrained (ours) & -- & -- & -- & 65.9 \\
\midrule
\multicolumn{5}{@{}l}{\textit{GrabMyo, day 1 $\to$ days 8 and 29}} \\
\gls{lda}~\cite{eddy2025libemg}$^c$ & -- & 83.1 & 64.5 & -- \\
\acrshort{mlp}~\cite{eddy2025libemg}$^c$ & 65.3k & 82.4 & 66.3 & -- \\
\textbf{Ours} & 15.7k & 87.1 & 62.6 & \textbf{86.9} \\
\gls{lda}, retrained (ours) & -- & -- & -- & 80.1 \\
\bottomrule
\end{tabular}
\par\smallskip
\raggedright\scriptsize $^a$As reported in~\cite{touko2026}. $^b$Adaptive batch normalisation / fine-tuned / \gls{maml} adapters. $^c$All 43 subjects.\par
\end{table}

\paragraph{Calibration budget}
At every budget, our proposed architecture is above both the \gls{lda} and the readout refit alone (Fig.~\ref{fig:budget}). On DB6 it is above both by 1.5 points with one repetition (7/10, $p=0.08$) and by 3 to 7 from two on (10/10, $p=0.002$), and on GrabMyo by 7 to 11 (36 to 38/38, $p<10^{-9}$). On DB6, the step from one repetition to two is large partly because odd and even repetitions of a grasp use two different objects.

\paragraph{The encoder}
To show the contribution of the different parts of the encoder, we changed them one at a time and retrained the network (Fig.~\ref{fig:ablation}a). With one or two resonator bands, the network loses 1.2 to 4.5 points on both datasets, whereas a fourth band adds only 0.2 and 0.3 points for 30\% more parameters and events. Both stages of the cascade are needed. The slow one alone loses 3.6 points on DB6 and the fast one alone 8.6 on GrabMyo, so the network depends on both the present and the recent past. The time constants and the event step matter less, as changing them by a factor of two moves accuracy on DB6 by at most one point. We keep the values that send the fewest events without losing accuracy. Dendrites are the choice that depends on the dataset. Removing them on GrabMyo, whose channels correlate at 0.79 (DB6 0.06), loses $6.8\pm0.5$ points (0/38). Conversely, adding them on DB6 doubles the parameters and events yet changes nothing ($+0.3\pm0.3$, $p=0.56$).

\paragraph{The recalibration}
We also ablated the recalibration on the same network (Fig.~\ref{fig:ablation}b). The skip path has the largest impact. Without it, the readout refit alone loses 4.3 points on DB6 and 11.2 on GrabMyo. Reading every stage instead of only the slow one adds $0.6\pm0.2$ points on DB6 ($p=0.02$) and $0.15\pm0.09$ points on GrabMyo, but costs 45 and 23 times as many skip events and twice as much calibration memory, so we use only the slow stage. Without the logarithm, the path loses 0.9 and 1.2 points. With the logarithm, analog levels instead of events gain 1.0 point on DB6 and 0.4 on GrabMyo, but the path then works at every step rather than only when a level changes.

\subsection{Comparison with published results}
\label{sec:sota}
Two works report results under protocols close to ours: Touko et al.~\cite{touko2026} on DB6 and LibEMG~\cite{eddy2025libemg} on GrabMyo (Table~\ref{tab:sota}). Neither protocol matches ours exactly. Touko et al.\ score all of sessions 6--10, so we do the same here, even though session~6 tuned our recalibration. On the training days, our 6.6k-parameter network matches their 47k-parameter causal \gls{tcn} (79.6 vs. 78.6\% within-session accuracy, on different held-out data). Without recalibration, our cross-session accuracy is lower (53.3 vs. 59.4\%). Recalibrated on 21 movements, in one read and forward only, it reaches 72.8\% accuracy. That is above their label-free causal adaptive batch normalization (67.9\%) and their fine-tuned adapters (70.0\%), and 1.3 points below their adapters meta-learned by backpropagation (74.1\%). Their adapters need 558.4\,kB of memory in total, as reported. Ours keeps none of the recording and writes only 520 readout weights, and at most 344 skip weights. The 27\,KiB of sums it holds while calibrating are freed once the fit is solved. Together with the 6.6k parameters, they come to about 53\,KiB in single precision. On GrabMyo, where, to our knowledge, no recalibrated cross-day result has been published, the network without recalibration is below LibEMG's \gls{lda} and \acrfull{mlp} on wavelet-energy features (62.6 against 64.5--66.3\%), and above their \gls{lda} on Hudgins' features (57.2\%), and recalibrated it reaches 86.9\%.

\section{Conclusion}
\label{sec:conclusion}

This paper presented a small decoder, built solely from neuron dynamics, that can classify \gls{semg} as accurately as conventional decoders. Our decoder has no window, convolution, or vote: resonators extract the band amplitudes, two leaky stages hold the present and the recent past, and events are sent only when they change. With 6.6k parameters, it matches the accuracy of a causal \gls{tcn} seven times larger on the training days of DB6. We also investigated whether such a decoder can be cheaply updated to a new day, and showed that it can. With the encoder and the spiking layer frozen, a closed-form refit of the readout, together with the event skip path from the encoder's slow stage, is performed in a single forward pass over 21 labeled movements, with no gradient and no stored recording. It raises accuracy on later days of DB6 from 52.6 to 72.8\%, 6.6 points above a retrained \gls{lda} and 1.3 points below adapters meta-learned by backpropagation. On GrabMyo, with monopolar rather than differential sensors, the same encoder, network, and recalibration achieve 86.9\%, within 0.2 points of the training day.

Taken together, these results show that neuron dynamics are a natural fit for biosignals. They do the averaging that windows do in conventional decoders, and they keep the decoder small enough to be recalibrated on a new day forward only, from a few labeled movements.

\bibliographystyle{IEEEtran}
\bibliography{references}

\end{document}